\documentclass[letterpaper]{article} 
\usepackage{aaai2027}  
\usepackage[hyphens]{url}  
\usepackage{graphicx} 
\usepackage{natbib}  
\usepackage{caption} 
\usepackage{algorithm}
\usepackage{algorithmic}

\usepackage{newfloat}
\usepackage{listings}
\DeclareCaptionStyle{ruled}{labelfont=normalfont,labelsep=colon,strut=off} 
\floatstyle{ruled}
\newfloat{listing}{tb}{lst}{}
\floatname{listing}{Listing}

\usepackage{booktabs}

\usepackage{multirow}  

\usepackage{dblfloatfix}

\usepackage{arydshln}

\usepackage{booktabs}

\usepackage{makecell}

\usepackage{subcaption}

\usepackage{amsmath,amssymb}

\title{LiMo: Cross-Scale Collaboration for Mitigating Hallucinations in Large Vision-Language Models}
\author{Zhiqi Li, Hanzu Zhang, Wei Suo\corresponding, Ji Ma, Mingyu Fu, Peng Wang}
\affiliations{
    School of Computer Science, Northwestern Polytechnical University, China.\\
    \{lizhiqi,jojo688,maji,fumy\}@mail.nwpu.edu.cn,
    \{suowei,peng.wang\}@nwpu.edu.cn\\

}

\begin{document}

\maketitle

\begin{abstract}
Recent studies have demonstrated that larger models generally achieve better overall reasoning capabilities. However, we observe an intriguing phenomenon: scaling improves object coverage more consistently than it reduces hallucination; larger models describe more visually present objects, yet still hallucinate on many instances where smaller models respond correctly. Our token-level analysis further reveals a scale-consistent distinction between grounded and hallucinated predictions. Grounded objects are associated with concentrated visual attention and low output uncertainty, whereas hallucinated objects exhibit diffuse attention and higher uncertainty, making them more susceptible to complementary cross-scale signals. Building on these findings, we propose LiMo, a training-free framework that enables collaboration between small and large models while retaining the large model as the primary generator. LiMo combines their visual attention through Cross-scale Attention Collaboration and calibrates their output logits through Cross-scale Logit Calibration. Experiments across multiple benchmarks and LVLM families demonstrate that LiMo consistently mitigates hallucinations while preserving object coverage, with substantially lower inference cost than conventional contrastive decoding methods.
\end{abstract}

\begin{links}
    \link{Code}{https://github.com/ASGO-MM-Lab/LiMo}
\end{links}

\section{Introduction}

Large Vision-Language Models (LVLMs) have attracted tremendous attention due to their broad applicability across a wide range of tasks, including general visual understanding, medical assistance, and autonomous driving~\cite{qwen25vl,medical,autodrive}. Despite their impressive capabilities, LVLMs remain susceptible to hallucination, whereby they generate objects, attributes, or relationships that are inconsistent with the visual input. Such unfaithful outputs substantially undermine model reliability and hinder the deployment of LVLMs, especially in safety-critical scenarios such as medical reporting~\cite{tang2022medical} and autonomous driving~\cite{wang2024driving}.

To alleviate the hallucination issue, substantial efforts have been proposed and they can be broadly categorized into training-based and training-free strategies.
\begin{figure}[t]
\centering
\includegraphics[width=0.98\columnwidth]{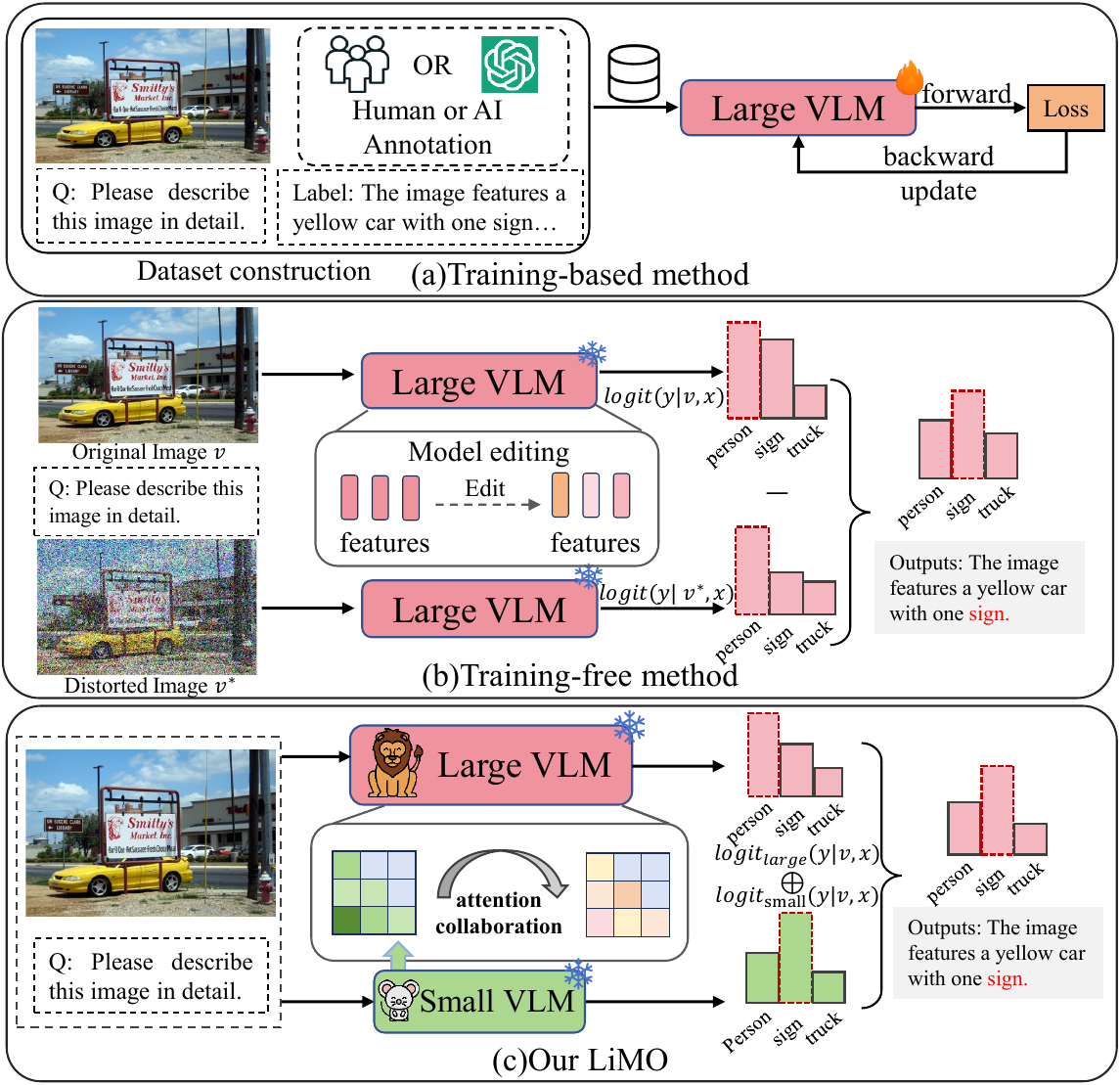}
\caption{Paradigm comparison of different hallucination alleviation methods. (a) Training-based methods retrain LVLMs with high-quality data. (b) Training-free methods contrast output distributions or edit internal representations. (c) Our LiMo enables cross-scale collaboration by merging the attention and output logits of a small and a large model.}
\label{fig_1}
\end{figure}
As shown in Fig.~\ref{fig_1}(a), the first research line involves creating high-quality instruction-tuning datasets and retraining the models to reduce hallucinations~\cite{trainbase1,tainbase2,tainbase3,trainbase4}. However, this strategy requires a carefully designed data construction process and high training costs.
In contrast, as illustrated in Fig.~\ref{fig_1}(b), training-free methods aim to contrast logit scores~\cite{VCD, ICD, M3ID, opera} or modify internal representations~\cite{yuan2025flexac,jiang2024interpreting,liu2025reducing} at each decoding step. As a post-hoc correction mechanism, this paradigm can effectively reduce hallucinations without requiring additional training.

Although significant progress has been made, these existing approaches mostly concentrate on specific models and ignore related discussions about model scales. In practice, popular model families such as LLaVA~\cite{llava15} and Qwen2.5-VL~\cite{qwen25vl} provide a range of size variants; we therefore first study hallucination across these scales. Scaling is generally expected to improve capability~\cite{kaplan2020scaling,qwen3}, yet our analysis reveals a counterintuitive phenomenon: increasing model scale improves object recall more consistently than it reduces hallucination. Larger models generally recognize and describe more objects that are genuinely present in an image, thereby achieving broader object coverage. However, hallucination is not fully resolved by scaling. In some settings, larger variants even exhibit higher hallucination rates; in others, although their overall hallucination metrics are improved, there remain a substantial number of samples for which smaller models produce correct responses while larger models hallucinate. This behavior may be partly attributed to their different generation tendencies. Larger models generate richer and more detailed descriptions, but their broader semantic coverage also creates more opportunities to introduce visually unsupported content. Smaller models, in contrast, tend to generate more conservatively and therefore produce fewer unsupported objects, although they may omit some valid visual details.

These observations indicate that smaller models retain valuable strengths in hallucination. A natural question thus arises: \textbf{\textit{Can we preserve the high object recall of a large model while leveraging the valuable conservative behavior of a smaller model on hallucination-prone predictions?}} To investigate the feasibility of such cross-scale collaboration, we analyze the visual attention and output logits associated with grounded and hallucinated object tokens.
Across model scales, we consistently find that grounded objects are generated with concentrated visual attention and low logit uncertainty. In other words, when an LVLM predicts an object that is truly present, both its visual evidence and output distribution are well concentrated, making the prediction relatively resistant to external perturbations. By contrast, hallucinated objects exhibit more dispersed visual attention and higher logit uncertainty on average. These predictions are consequently less stable and more susceptible to complementary signals from another model. This shared uncertainty structure indicates that cross-scale fusion can selectively correct hallucination-prone outputs while largely preserving confident, visually grounded content.

Building on these findings, we propose \textbf{LiMo} (short for the Lion and the Mouse\footnote{The name is inspired by Aesop's fable, which conveys that those who appear small or insignificant can still play a critical role.}), a simple training-free framework for multi-scale model collaboration. As shown in Fig.~\ref{fig_1}(c), LiMo retains the large model as the primary generator and uses a lightweight small model as a complementary corrector. Specifically, Cross-scale Attention Collaboration (CAC) merges the models' attention signals to refine the large model's visual grounding, while Cross-scale Logit Calibration (CLC) calibrates their output logits to suppress unsupported predictions. In this way, LiMo substantially reduces hallucinations in the large model while preserving the detail and object coverage of its responses, without requiring human annotations or parameter updates.

Extensive experiments across multiple hallucination benchmarks and LVLM families demonstrate that LiMo consistently reduces hallucinations while maintaining strong object recall and reasoning performance, with limited additional computational cost. Our main contributions are summarized as follows:

1) We systematically investigate hallucination across model scales and reveal their complementary strengths: larger models generally provide broader object coverage, while smaller models can exhibit more conservative generation with lower hallucination tendency.

2) We reveal a scale-consistent distinction between grounded and hallucinated object tokens: grounded predictions have concentrated visual attention and low logit uncertainty, while hallucinated predictions have dispersed attention and high uncertainty. This finding provides the empirical foundation for cross-scale collaboration.

3) We propose LiMo, a simple training-free collaboration framework that merges cross-scale attention and output logits. LiMo effectively suppresses hallucinations while preserving high object coverage at a lower inference cost than conventional contrastive decoding methods.
\section{Related work}

\textbf{Large Visual-Language Models.}
Large Vision-Language Models (LVLMs)~\cite{llava15,qwen25vl,dai2023instructblip,zhu2023minigpt} typically consist of a visual encoder (\emph{e.g.,} CLIP~\cite{radford2021learning}) and a large language model (\emph{e.g.,} LLaMA~\cite{touvron2023llama}), which are connected through a cross-modal alignment module to enable joint visual-textual understanding. 
These models have achieved remarkable success across various multimodal tasks such as image captioning~\cite{zeng2024meacap,suo2025octopus}, referring expression comprehension~\cite{chen2025revisiting,lu2024lgr} and visual question answering~\cite{li2024configure,fu2025accm}. As a pioneer, the LLaVA first proposes an end-to-end architecture that connects a pre-trained visual encoder and a large language model via a linear projection layer with a two-stage training paradigm. Compared to LLaVA, Qwen2.5-VL introduces improvements with an efficient visual encoder and support for dynamic resolution image processing, outperforming previous methods in multiple benchmark tests.
However, despite their impressive performance, LVLMs often suffer from hallucination problems~\cite{ICLRsuo,Ma_2026_CVPR} that severely hinder their deployment in real-world applications. In this work, we focus on alleviating hallucination by investigating the impact of model scale.

\textbf{Hallucination in LVLMs.}
The first research line typically enhances visual grounding by collecting high-quality training data or introducing counterfactual samples to reduce reliance on textual priors~\cite{trainbase1, tainbase2, tainbase3, trainbase4}. Although these methods can effectively suppress hallucinations, they require substantial annotation efforts and computational resources. 
In contrast, training-free methods provide an alternative strategy by contrasting model outputs from the original input~\cite{VCD,ICD,AVISC,opera} or editing internal representations~\cite{yuan2025flexac,jiang2024interpreting,liu2025reducing}.  
Different from the above paradigms, our method enables cross-scale collaboration between a small and a large model by integrating their visual-attention signals and output logits.

\section{Preliminary}
\label{Preliminary}

\subsection{Large Vision Language Models}

Recent Large Vision-Language Models (LVLMs) typically comprise three key components: a visual encoder, a connector module (\emph{e.g.,} linear projection network~\cite{llava15} or Q-Former~\cite{dai2023instructblip}), and a Large Language Model (LLM). 
At each generative step, the vision-language model with parameters $\theta$ generates an output $y_t$ by jointly modeling the interactions between the textual query $q$ and visual input $v$ in an auto-regressive paradigm. 
Formally, the above operations can be formulated as:
\begin{equation}
    y_t \sim p_{\theta}(y_t \mid v, q, \mathbf{y}_{<t}) = \operatorname{softmax}\left(\operatorname{logit} (y_t \mid v, q, \mathbf{y}_{<t} ; \theta)\right)
\end{equation}
where ${y}_{<t}$ denotes the response generated before time step $t$ and the $\operatorname{logit}(\cdot)$
 represents the logits computation over a vocabulary set $\mathcal{V}$.

With the advancement of research, it has been observed that models with larger parameter scales~(\emph{i.e.,} larger $\theta$) generally demonstrate stronger reasoning capabilities, which is known as the scaling law~\cite{qwen3,zhu2025internvl3}. However, a persistent challenge remains: the hallucination problem, which refers to cases where the generated text fails to faithfully reflect the visual content of a given image. This issue continues to undermine the reliability and trustworthiness of vision-language models in real-world applications.
In this paper, we focus on the hallucination problem from the perspective of model scaling, aiming to investigate: \textbf{\textit{whether scaling up an LVLM consistently yields more visually faithful responses.}} To answer this question, we conduct experiments on the LLaVA family across model scales from 1.5B to 13B.

\begin{figure}[t]
\centering
\includegraphics[width=\columnwidth]{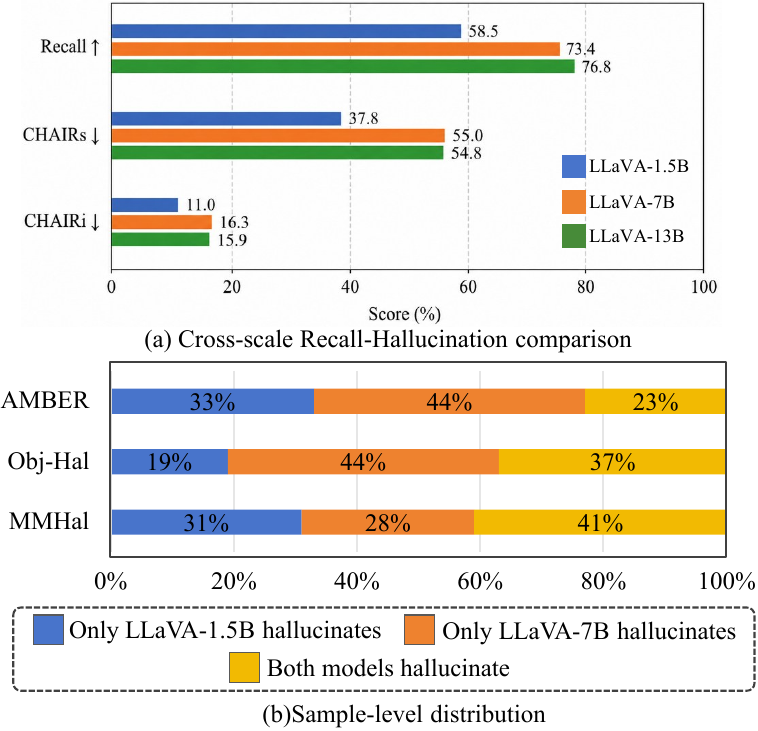}  
\caption{
Hallucinations across model scales.
(a) Object recall and CHAIR scores of different-sized LLaVA models on Object HalBench. Scaling consistently improves recall but does not correspondingly reduce hallucination.
(b) Sample-level hallucination distribution between LLaVA-1.5B and LLaVA-7B across three benchmarks. A considerable proportion of errors occur only in the larger model, demonstrating the complementary value of the smaller model.
}
\label{fig_2}  
\end{figure}

\subsection{Hallucinations Across Model Scales}
\label{sec3.2}

In this section, we investigate how model size affects two complementary aspects of LVLM responses: the extent to which visually present objects are covered and the tendency to mention objects unsupported by the ground-truth annotations. We refer to the former as \emph{object coverage} and quantify it using object recall, which measures how comprehensively a model mentions the ground-truth objects in an image without conflating this property with overall response accuracy. Correspondingly, an object mention is regarded as hallucinated if the mentioned object is absent from the ground-truth object list.

Specifically, we randomly sample 500 images from Object HalBench~\cite{CHAIR} and prompt each model with ``Please describe this image in detail.'' We evaluate three LLaVA variants of different scales and report object recall together with $\mathrm{CHAIR}_{s}$ and $\mathrm{CHAIR}_{i}$. Object recall measures the proportion of ground-truth objects mentioned in the generated response. $\mathrm{CHAIR}_{s}$ measures the proportion of responses containing at least one hallucinated object, while $\mathrm{CHAIR}_{i}$ measures the proportion of hallucinated object mentions among all generated object mentions.
As shown in Fig.~\ref{fig_2}(a), increasing the model size from 1.5B to 7B and 13B consistently improves object recall from 58.5\% to 73.4\% and 76.8\%, respectively. This result confirms that larger models recognize and describe a broader range of objects that are genuinely present in the image. However, the improvement in recall is not accompanied by a corresponding reduction in hallucination. Specifically, $\mathrm{CHAIR}_{s}$ increases from 37.8\% for the 1.5B model to 55.0\% and 54.8\% for the 7B and 13B models, while $\mathrm{CHAIR}_{i}$ increases from 11.0\% to 16.3\% and 15.9\%.
Furthermore, we compare the sample-level hallucination distributions of the 1.5B and 7B models on AMBER, Object HalBench, and MMHal. As shown in Fig.~\ref{fig_2}(b), among samples where at least one model hallucinates, 28\%--44\% are hallucinated only by the larger model. This indicates that there remain a substantial number of samples for which the smaller model produces a correct response while the larger model hallucinates.

These results suggest that scaling broadens valid object coverage more consistently than it improves visual faithfulness. Larger models generate richer descriptions, but their broader semantic coverage also creates more opportunities to introduce visually unsupported objects. Meanwhile, smaller models retain valuable complementary correctness on hallucination-prone samples.

\begin{figure}[t]
    \centering
    \includegraphics[width=\columnwidth]
    {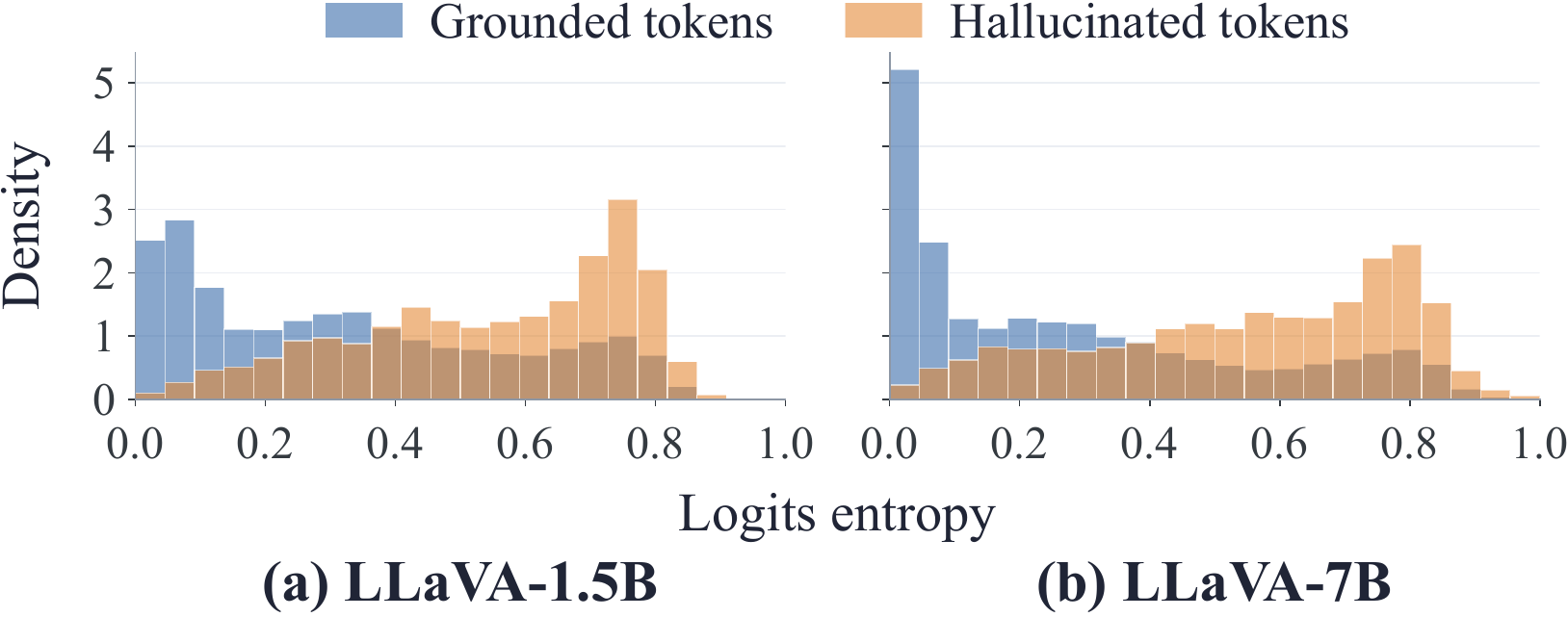}
    \caption{
    Output-logit entropy distributions of grounded and hallucinated
    object tokens for LLaVA-1.5B and LLaVA-7B.
    Grounded tokens consistently exhibit lower entropy, whereas
    hallucinated tokens are concentrated in higher-entropy regions,
    indicating greater output uncertainty.
    }
    \label{fig3}
\end{figure}

\subsection{Comprehensive Token-Level Analysis}
\label{sec:token_analysis}

These findings raise a key question: \textbf{\textit{Can the conservative generation tendency of a small model help suppress unsupported predictions without sacrificing the broad object coverage of a large model?}} To investigate the feasibility of such cross-scale collaboration, we further analyze grounded and hallucinated object tokens on Object HalBench in both the output and visual-attention spaces.

We divide the object tokens generated by each model into \emph{grounded tokens}, whose object categories appear in the ground-truth object list, and \emph{hallucinated tokens}, whose categories are absent from that list. We first examine uncertainty in the output space using the entropy of the vocabulary-level logit distribution~\cite{entropybook,shannon}, where lower entropy indicates a more concentrated and confident prediction. As shown in Fig.~\ref{fig3}, grounded tokens consistently have lower output-logit entropy than hallucinated tokens in both small and large models.

\begin{figure}[t]
    \centering
    \includegraphics[width=\columnwidth]
    {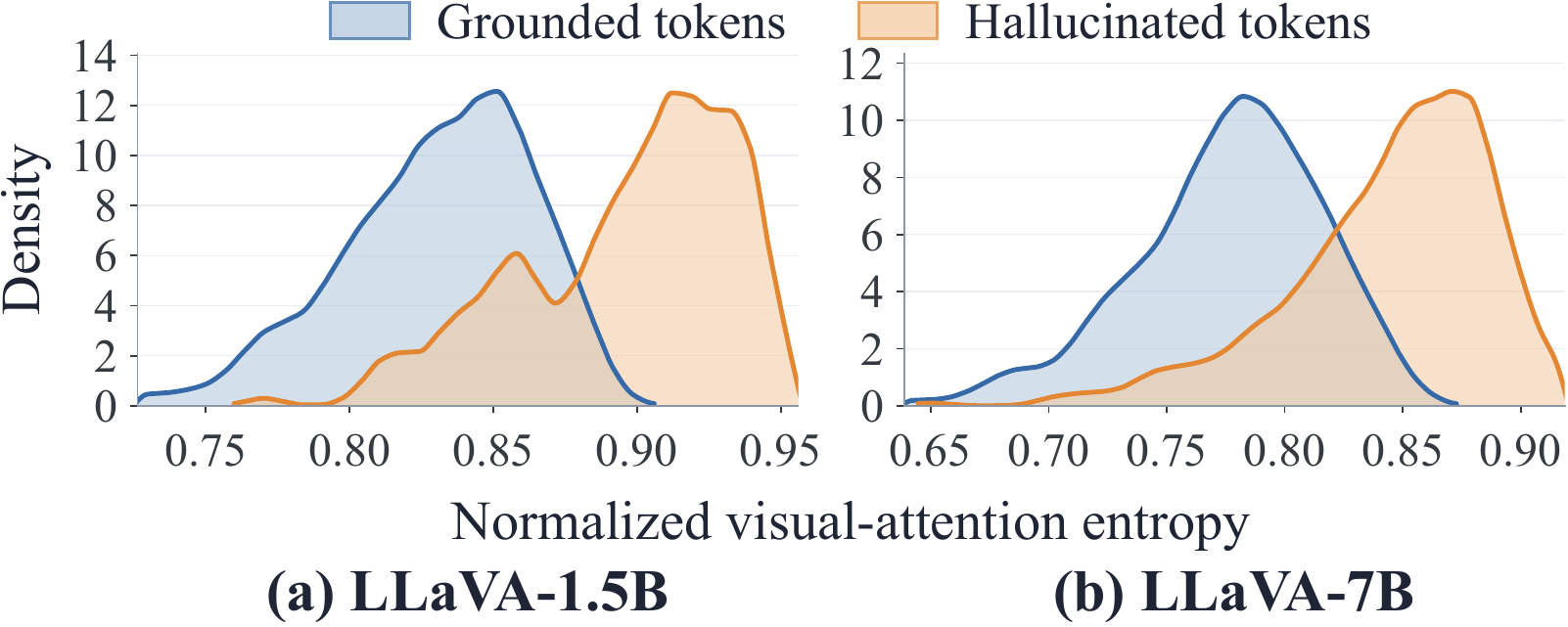}
    \caption{
    Normalized visual-attention entropy distributions of grounded and
    hallucinated object tokens for LLaVA-1.5B and LLaVA-7B.
    Grounded tokens exhibit lower entropy and more concentrated visual
    attention, whereas hallucinated tokens show more diffuse
    visual-attention patterns.
    }
    \label{fig4}
\end{figure}

We next analyze uncertainty in the model's internal visual evidence by following the attention-entropy formulation of~\cite{li2026visualblur}. For an object token generated at decoding step $t$, let $a_{t,i}^{(l,h)}$ denote the attention weight from the current decoding position to the $i$-th visual token at decoder layer $l$ and attention head $h$. We first average the visual-attention weights over all $H$ heads and normalize them across the $N$ visual tokens:
\begin{equation}
\bar{a}_{t,i}^{(l)}
= \frac{1}{H}\sum_{h=1}^{H}a_{t,i}^{(l,h)},
\qquad
p_{t,i}^{(l)}
= \frac{\bar{a}_{t,i}^{(l)}}{\sum_{j=1}^{N}\bar{a}_{t,j}^{(l)}}.
\end{equation}
Because visual-token attention is more pronounced in the early decoder layers and diminishes in deeper layers~\cite{chen2024fastv,bi2025unveiling}, we compute the normalized attention entropy over the early decoder layers, denoted by $\mathcal{L}_{\mathrm{early}}$, and average their values:
\begin{equation}
\mathcal{E}_{t}^{\mathrm{attn}}
= \frac{1}{|\mathcal{L}_{\mathrm{early}}|}
\sum_{l\in\mathcal{L}_{\mathrm{early}}}
\left[
-\frac{1}{\log N}
\sum_{i=1}^{N}
p_{t,i}^{(l)}\log\!\left(p_{t,i}^{(l)}+\epsilon\right)
\right],
\end{equation}
where $\epsilon>0$ is a small constant for numerical stability. A lower $\mathcal{E}_{t}^{\mathrm{attn}}$ indicates concentrated visual grounding, whereas a higher value reflects a more dispersed attention pattern. As shown in Fig.~\ref{fig4}, grounded tokens consistently exhibit lower attention entropy than hallucinated tokens across model scales.

\subsection{Discussion}
\label{sec:discussion}
\begin{figure}[t]
    \centering
    \includegraphics[width=\columnwidth]{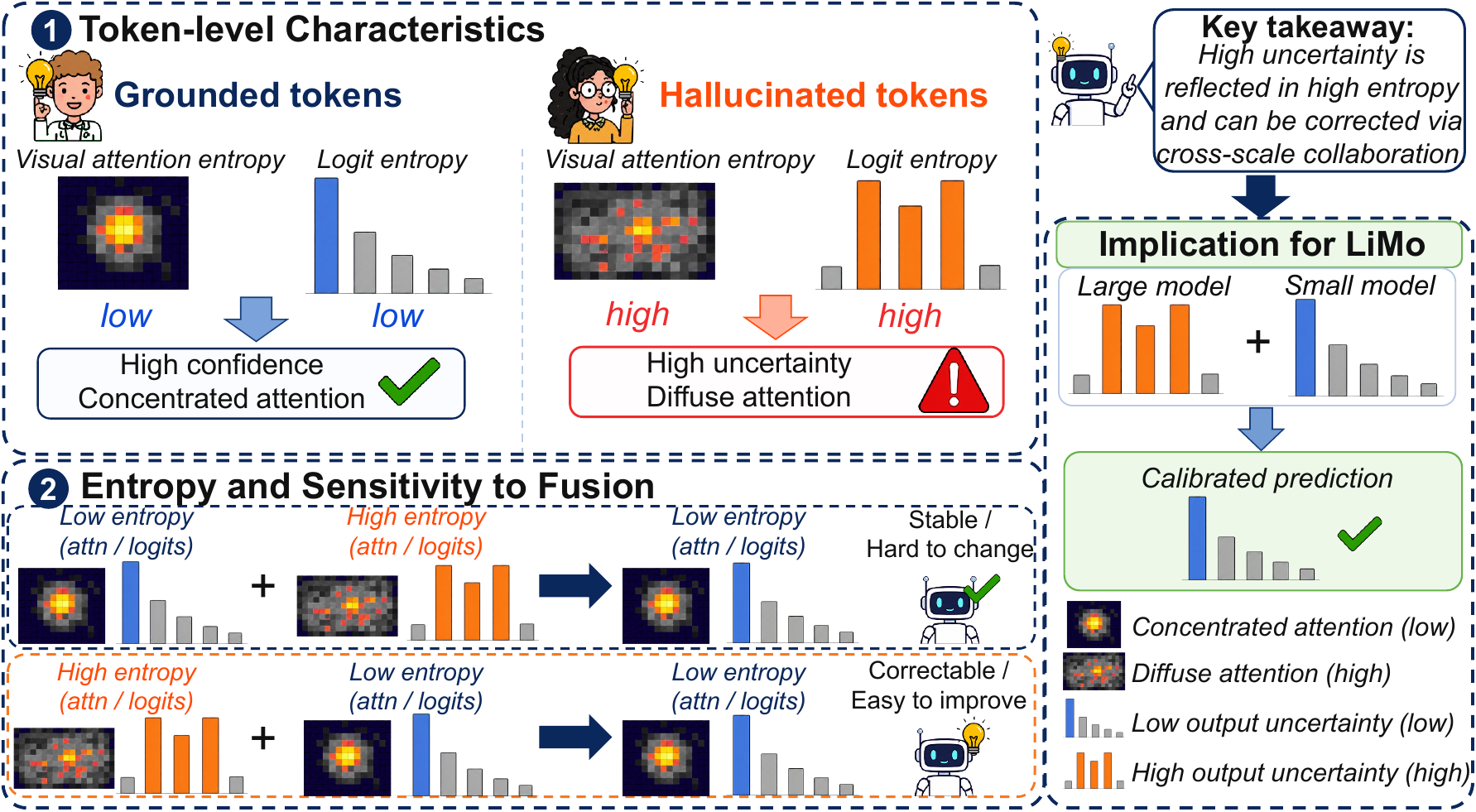}
    \caption{Token-level characteristics and sensitivity to fusion. Predictions with high uncertainty can be more sensitive to cross-scale fusion.}
    \label{fig:token_entropy_logic}
\end{figure}

Our analysis reveals complementary strengths across model scales: larger models provide broader and richer object coverage, while smaller models tend to be more conservative and visually faithful. As summarized in Fig.~\ref{fig:token_entropy_logic}, our token-level analysis further shows that grounded tokens exhibit concentrated visual attention and low output uncertainty across scales, whereas hallucinated tokens are characterized by dispersed attention and higher uncertainty. These properties make hallucinated predictions more responsive to cross-model intervention than well-grounded predictions. Collectively, these findings motivate a collaborative framework that combines the complementary attention and output distributions of small and large models to suppress hallucinations while preserving detailed visual content.

\begin{figure*}[t]
    \centering
    \includegraphics[width=\textwidth]{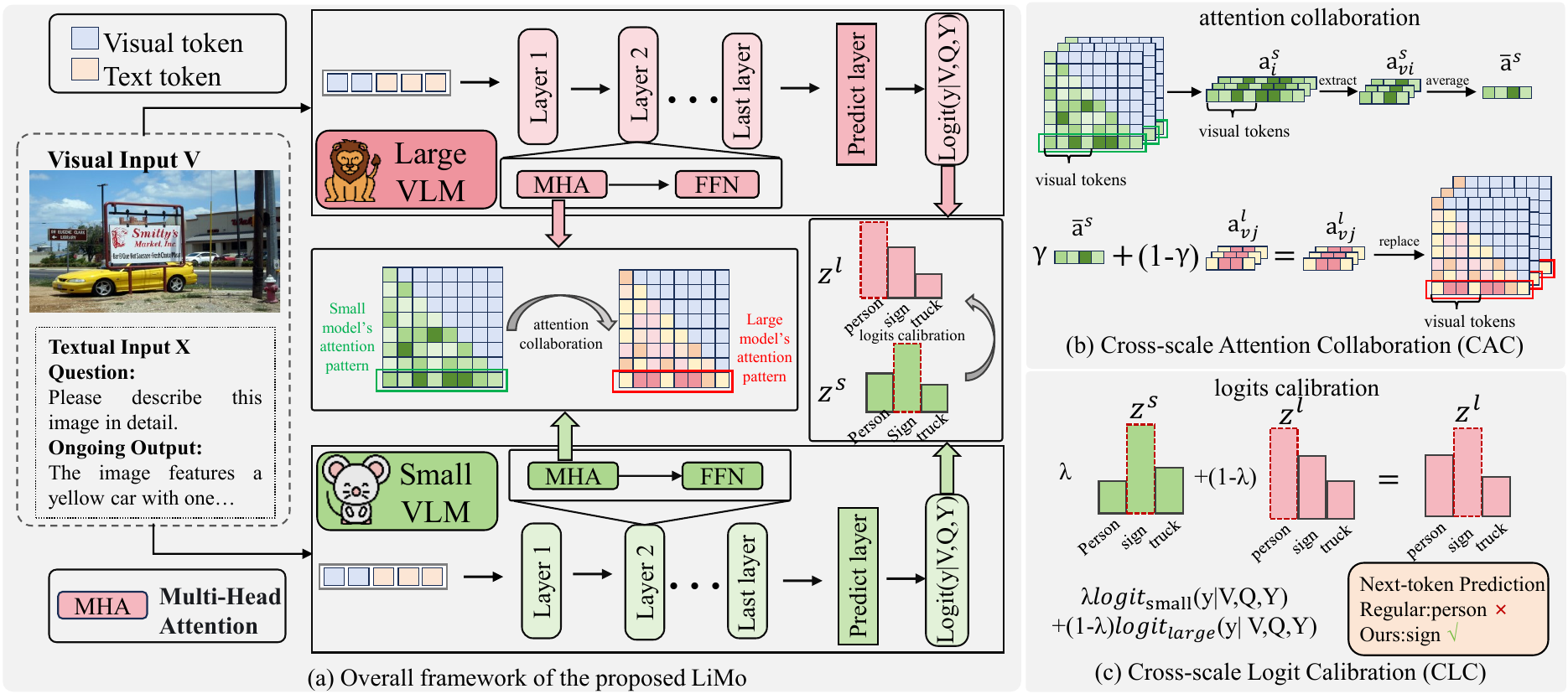}
    \caption{
    \textbf{Overview of LiMo.}
    (a) \textbf{Overall framework.} LiMo enables training-free cross-scale collaboration while retaining the large model as the primary generator.
    (b) \textbf{Cross-scale Attention Collaboration (CAC).} The models' visual-attention signals are combined to refine visual grounding.
    (c) \textbf{Cross-scale Logit Calibration (CLC).} Their output logits are combined to suppress uncertain, hallucination-prone predictions while preserving confident, grounded content.
    }
    \label{method}
\end{figure*}

\begin{table*}[t]
\centering
{\small
\setlength{\tabcolsep}{3.2pt}
\begin{tabular}{@{}l|ccc|cccc|c@{}}
\toprule
 & \multicolumn{3}{c|}{\textbf{Object HalBench}} & \multicolumn{4}{c|}{\textbf{AMBER}} & \multirow{2}{*}{\raisebox{-0.6ex}{\textbf{TFLOPS}$\downarrow$}} \\
\cmidrule(lr){2-4} \cmidrule(lr){5-8}
 & CHAIR$_s$$\downarrow$ & CHAIR$_i$$\downarrow$ & Recall$\uparrow$ & CHAIR$\downarrow$ & Cover.$\uparrow$ & HalRate$\downarrow$ & Cog.$\downarrow$ &  \\
\midrule
LLaVA-1.5B\cite{zhou2024tinyllava} & 37.8 & 11.0 & 58.5 & 9.0 & 36.3 & 27.7 & 1.1 & 2.31 \\
\cmidrule(lr){1-9}
LLaVA-1.5-7B\cite{llava15} & 55.0 & 16.3 & 73.4 & 8.0 & 44.5 & 31.0 & 2.2 & 9.07 \\
+VCD\cite{VCD} & 54.4 & 16.6 & 73.6 & 6.7 & 46.5 & 27.8 & 2.0 & 18.14 \\
+M3ID\cite{M3ID} & 56.6 & 15.7 & 73.7 & 6.0 & \textbf{48.9} & 26.0 & 1.5 & 18.25 \\
+AVISC\cite{AVISC} & 53.7 & 13.1 & 70.2 & 6.3 & 46.6 & 25.6 & 2.0 & 18.31 \\
+MemVR\cite{zou2025memvr}$^\dagger$ & 50.4 & 14.3 & 74.2 & 5.9 & 48.3 & 24.7 & 1.6 & -- \\
+LiMo (Ours) & \textbf{38.4} & \textbf{11.3} & \textbf{74.6} & \textbf{5.6} & 48.5 & \textbf{23.3} & \textbf{1.4} & \textbf{11.38} \\
\midrule
Qwen2.5-VL-3B\cite{qwen25vl}$^\dagger$ & 35.4 & 8.5 & 61.3 & 6.1 & 41.3 & 23.6 & 1.1 & 2.46 \\
\cmidrule(lr){1-9}
Qwen2.5-VL-7B\cite{qwen25vl}$^\dagger$ & 39.4 & 9.8 & 66.2 & 5.7 & 48.7 & 23.1 & 0.9 & 4.28 \\
+VCD\cite{VCD}$^\dagger$ & 36.8 & 9.5 & 66.7 & 4.7 & 50.4 & 20.2 & \textbf{0.5} & 8.58 \\
+M3ID\cite{M3ID}$^\dagger$ & 36.5 & 9.1 & 66.7 & 4.8 & 50.2 & 19.7 & \textbf{0.5} & 8.66 \\
+AVISC\cite{AVISC}$^\dagger$ & 35.7 & 8.9 & 65.5 & 4.5 & 50.6 & 19.3 & 0.6 & 8.72 \\
+LiMo (Ours) & \textbf{31.6} & \textbf{8.7} & \textbf{68.3} & \textbf{4.2} & \textbf{50.6} & \textbf{18.7} & 0.6 & \textbf{6.74} \\
\bottomrule
\end{tabular}
}
\caption{Generative hallucination results on Object HalBench and AMBER. $^\dagger$ denotes results reproduced with official implementations.}
\label{tab:halbench-amber-results}
\end{table*}

\begin{table*}[t]
\centering
{\small
\setlength{\tabcolsep}{2.3pt}
\begin{tabular}{@{}l|cc|cccccccc|c@{}}
\toprule
& \multicolumn{2}{c|}{\textbf{AMBER}}
& \multicolumn{8}{c|}{\textbf{POPE\_MSCOCO}}
& \multirow{3}{*}{\raisebox{-0.6ex}{\textbf{TFLOPS}$\downarrow$}} \\
\cmidrule(lr){2-3}
\cmidrule(lr){4-11}
& \multicolumn{2}{c|}{Discrimination}
& \multicolumn{2}{c}{Random}
& \multicolumn{2}{c}{Popular}
& \multicolumn{2}{c}{Adversarial}
& \multicolumn{2}{c|}{All}
& \\
& Acc. & F1
& Acc. & F1
& Acc. & F1
& Acc. & F1
& Acc. & F1
& \\
\midrule

LLaVA-1.5-7B\cite{llava15}
& 67.00 & 71.10
& 83.77 & 81.94
& 82.57 & 80.86
& 79.77 & 78.47
& 82.04 & 80.42
& 4.32 \\

+VCD\cite{VCD}
& 67.30 & 71.10
& 85.43 & 83.99
& 83.17 & 81.94
& 80.27 & 79.49
& 82.96 & 81.81
& 8.64 \\

+M3ID\cite{M3ID}
& 67.25 & 70.90
& 86.13 & 81.85
& 82.07 & 80.77
& 79.50 & 78.15
& 82.57 & 80.26
& 8.69 \\

+AVISC\cite{AVISC}
& 70.70 & 75.45
& 84.67 & 82.21
& 83.67 & 81.27
& \textbf{81.83} & 79.55
& 83.39 & 81.01
& 8.72 \\

+MemVR\cite{zou2025memvr}$^\dagger$
& 70.66 & 75.58
& 86.50 & 85.34
& 85.04 & 86.01
& 81.17 & 80.28
& 84.24 & 83.88
& -- \\

+LiMo (Ours)
& \textbf{70.80} & \textbf{76.00}
& \textbf{86.77} & \textbf{86.14}
& \textbf{85.53} & \textbf{85.04}
& 80.60 & \textbf{80.92}
& \textbf{84.30} & \textbf{84.03}
& \textbf{5.42} \\

\midrule

Qwen2.5-VL-7B\cite{qwen25vl}$^\dagger$
& 82.7 & 83.4
& 86.70 & 85.14
& 85.43 & 83.93
& 84.43 & 83.00
& 85.52 & 84.02
& 2.14 \\

+VCD\cite{VCD}$^\dagger$
& 83.8 & 85.3
& 87.93 & 86.41
& 86.87 & 85.39
& 85.93 & 84.51
& 86.91 & 85.44
& 4.29 \\

+M3ID\cite{M3ID}$^\dagger$
& 83.6 & 85.1
& 87.81 & 86.57
& 86.72 & 84.56
& 85.71 & 84.11
& 86.75 & 85.08
& 4.33 \\

+AVISC\cite{AVISC}$^\dagger$
& 84.1 & 85.4
& 87.98 & 86.35
& 86.56 & 85.23
& 85.34 & 84.38
& 86.63 & 85.32
& 4.36 \\

+LiMo (Ours)
& \textbf{84.4} & \textbf{85.7}
& \textbf{88.37} & \textbf{86.95}
& \textbf{87.40} & \textbf{86.02}
& \textbf{86.43} & \textbf{85.11}
& \textbf{87.40} & \textbf{86.03}
& \textbf{3.37} \\

\bottomrule
\end{tabular}
}
\caption{Discriminative hallucination results on AMBER and POPE. $^\dagger$ denotes results reproduced with official implementations.}
\label{tab:amber-pope-results}
\end{table*}

\section{Method}

Based on the above insights, we propose a simple yet effective framework (\emph{i.e.,} LiMo). LiMo retains the large model as the primary generator while exploiting the complementary strengths of a small model, thereby suppressing fabricated content without sacrificing the large model's high object coverage.
Our token-level analysis in Section~\ref{sec:token_analysis} shows that hallucination-prone predictions exhibit both diffuse visual attention and high output uncertainty, whereas grounded predictions are supported by concentrated attention and confident output distributions. This contrast suggests that cross-scale collaboration can preferentially refine unstable predictions while largely preserving well-grounded content.
As shown in Fig.~\ref{method}, LiMo realizes this collaboration through two modules: \textbf{C}ross-scale \textbf{A}ttention \textbf{C}ollaboration (CAC) and \textbf{C}ross-scale \textbf{L}ogit \textbf{C}alibration (CLC), which combine cross-scale information in the visual-attention and output spaces, respectively.
We next introduce each module in detail.

\subsection{Cross-scale Attention Collaboration}
Given an LVLM composed of stacked transformer blocks, it encodes an image and a textual query into 
${V} = \{v_i\}_{i=1}^{N}$ and ${Q} = \{q_i\}_{i=1}^{K}$, 
where $N$ and $K$ represent the number of visual and textual tokens, respectively. Each transformer block includes an attention operation and an MLP computation. At the $t$-th time step, given the previously generated tokens ${Y} = \{y_i\}_{i=1}^{t-1}$, 
the attention map for head $i$ can be formally expressed as:
\begin{equation}
\mathbf{a}_i = \operatorname{Softmax}\!\left(
\frac{(\hat{y}_{t-1} W_i^{q})({{H}} W_i^{k})^\top}{\sqrt{d}}
\right) \in \mathbb{R}^{N+K+(t-1)},
\end{equation}
where ${H}$ denotes the hidden states of $\operatorname{concat}[{V}; {Q}; {Y}]$, while $\hat{y}_{t-1}$ represents the hidden state corresponding to the last generated token. $W_i^{q}$ and $W_i^{k}$ are the query and key projection matrices for head $i$, and $d$ is the hidden dimension of the model.

Focusing on the visual-attention space, CAC incorporates the small model's complementary grounding cues to refine diffuse attention patterns in the large model.
As shown in Fig.~\ref{method}(b), we first extract the small model's attention map $\mathbf{a}_i^s$ and retain the entries corresponding to visual tokens, denoted by $\mathbf{a}_{vi}^s \in \mathbb{R}^{N_s}$, where $N_s$ is the small model's visual-token count.
To obtain a stable representation of its overall visual attention, we then average these vectors across all attention heads:
\begin{equation}
\bar{\mathbf{a}}^{s} \;=\; \frac{1}{H_s} \sum_{i=1}^{H_s} \mathbf{a}_{vi}^{s},
\end{equation}
where $H_s$ is the number of attention heads in the small model.
Similarly, for the larger model, we denote its visual attention vector for the $j$-th head as
$\mathbf{a}^{l}_{vj} \in \mathbb{R}^{N_l}$, where $N_l$ is the large model's visual-token count.
We describe CAC at the second decoder layer, which is our default setting.
If the two models use different visual-token grids, we align the head-averaged small-model attention to the large model's grid using area-based interpolation. For each receiving head $j$, we then rescale the aligned vector so that its entries sum to that head's original visual attention mass at the current decoding step. In Eq.~\eqref{eq:cac}, $\bar{\mathbf{a}}^{s}$ denotes this rescaled vector for head $j$.
\begin{equation}
\label{eq:cac}
\mathbf{a}^{l}_{vj} \;=\; \gamma \cdot \bar{\mathbf{a}}^{s} + (1-\gamma) \cdot \mathbf{a}^{l}_{vj},
\end{equation}
where $\gamma \in [0,1]$ controls the strength of cross-scale attention collaboration. The fused vector replaces only the visual-token entries. It preserves the receiving head's original visual attention mass and leaves all nonvisual entries unchanged, so the full attention row still sums to one.

\subsection{Cross-scale Logit Calibration}

Complementing the attention-level collaboration of CAC, CLC calibrates the output distribution through cross-scale logit collaboration, as illustrated in Fig.~\ref{method}(c).

In particular, we denote the logits of the larger and smaller models as $\mathbf{z}^l$ and $\mathbf{z}^s$, where $\mathbf{z}^l, \mathbf{z}^s \in \mathbb{R}^{|\mathcal{V}|}$ and $\mathcal{V}$ is the vocabulary set.
To integrate their complementary token-level evidence, we interpolate the output logits of the two models:
\begin{equation}
\label{eq.5}
{\mathbf{z}}^l = \lambda \cdot \mathbf{z}^s + (1 - \lambda) \cdot \mathbf{z}^l,
\end{equation}
where $\lambda \in [0,1]$ controls the contribution of the small model.
The fused logits ${\mathbf{z}}^l$ are then used for token prediction during decoding. Since confident, grounded predictions are relatively stable, they tend to be preserved under this cross-scale fusion. In contrast, uncertain, hallucination-prone predictions are more responsive to the complementary signal from the conservative small model. Through this output-level collaboration, CLC suppresses visually unsupported predictions while retaining the rich visual content captured by the large model.

\section{Experiment}
\label{sec:experiment}

\subsection{Experimental Setting}
\textbf{Evaluated LVLMs and Implementation Details.}
We evaluate the effectiveness of our method on two groups of popular open-source LVLMs including the LLaVA family~\cite{llava15} and Qwen2.5-VL family~\cite{qwen25vl}. Specifically, we use LLaVA-1.5B and Qwen2.5-VL-3B as ``smaller'' models, while LLaVA-7B and Qwen2.5-VL-7B are regarded as ``larger'' models.
We use the second decoder layer as the default for CAC, motivated by prior observations that early decoder layers attend strongly to visual tokens and begin to focus on specific image regions~\cite{chen2024fastv,bi2025unveiling}.
We set $\gamma$ to 0.5. Following the previous approach~\cite{VCD}, we set $\lambda$ to 0.5. We use ``Please answer this question in one word.'' and ``Please describe this image in detail.'' as our prompts.
All experiments are conducted on two 24GB RTX 3090 GPUs.
 
\textbf{Benchmarks.}
We evaluate our approach on three widely adopted benchmarks. 
(1) \textbf{POPE}~\cite{POPE} measures object hallucination with yes-or-no questions about object presence in images.
(2) \textbf{Object HalBench}~\cite{CHAIR} assesses hallucination in image captioning using images from MSCOCO, where object hallucination is evaluated with CHAIR scores.
(3) \textbf{AMBER}~\cite{AMBER} combines generative and discriminative tasks, focusing on hallucinations in object existence, attributes, and relationships. Generative performance is measured by CHAIR, and discriminative by F1.

\subsection{Quantitative Evaluation}
Tables~\ref{tab:halbench-amber-results} and~\ref{tab:amber-pope-results} compare LiMo with existing methods on generative and discriminative tasks, respectively. Among methods evaluated under our unified protocol, LiMo achieves the best overall hallucination mitigation across both the LLaVA and Qwen2.5-VL families while preserving or improving object coverage. Notably, it reduces the hallucination of LLaVA-7B to nearly the small-model level while retaining high recall, and consistently improves overall accuracy and F1 on AMBER and POPE. LiMo also requires substantially fewer TFLOPS than conventional contrastive decoding methods, which approximately double the baseline inference cost.

\begin{table}[t]
\centering
{\small
\setlength{\tabcolsep}{4.5pt}
\begin{tabular}{lccc}
\toprule
\textbf{\#} & \textbf{Method} & \textbf{CHAIR\textsubscript{i}$\downarrow$} & \textbf{CHAIR\textsubscript{s}$\downarrow$} \\
\midrule
1 & LLaVA-1.5B (Baseline)       & 11.0 & 37.8 \\
2 & LLaVA-7B (Baseline)    & 16.3 & 55.0 \\
\midrule
3 & LLaVA-7B + CLC  & 13.6 & 45.8 \\
4 & LLaVA-7B + CAC    & 15.0 & 43.2 \\
5 & LLaVA-7B + LiMo & \textbf{11.3} & \textbf{38.4} \\
\bottomrule
\end{tabular}
}
\caption{Component ablation on Object HalBench.}
\label{tab:ablation}
\end{table}

\subsection{Ablation Study}
Table~\ref{tab:ablation} evaluates each LiMo component on Object HalBench~\cite{CHAIR}. CLC reduces CHAIR\textsubscript{i}/CHAIR\textsubscript{s} by 2.7/9.2 points, while CAC yields reductions of 1.3/11.8 points. CLC performs better on CHAIR\textsubscript{i}, whereas CAC brings a larger improvement on CHAIR\textsubscript{s}, indicating complementary effects. Combining both modules achieves the best results (11.3/38.4).

\subsection{Effect of CAC Layer Selection}
\label{5.5sec}
To examine how the placement of CAC affects object hallucination, we apply it at different decoder layers within LiMo and evaluate the resulting performance on Object HalBench. As shown in Table~\ref{tab:cac_layers}, the second layer achieves the lowest hallucination scores. Performance then degrades across later layers, suggesting that cross-scale attention is more effective in earlier decoder layers.

\begin{table}[t]
\centering
{\small
\setlength{\tabcolsep}{7pt}
\begin{tabular}{lcc}
\toprule
\textbf{Decoder Layer} & \textbf{CHAIR$_S$ $\downarrow$} & \textbf{CHAIR$_I$ $\downarrow$} \\
\midrule
Layer 1 & 45.7 & 14.2 \\
Layer 2 (default) & \textbf{38.4} & \textbf{11.3} \\
Layer 3 & 50.3 & 15.1 \\
Layer 4 & 53.6 & 15.8 \\
Layer 5 & 55.1 & 16.2 \\
\bottomrule
\end{tabular}
}
\caption{Effect of the CAC decoder layer on Object HalBench.}
\label{tab:cac_layers}
\end{table}

\subsection{Qualitative Evaluation}
\begin{figure}[t]
\centering
\includegraphics[width=\columnwidth]{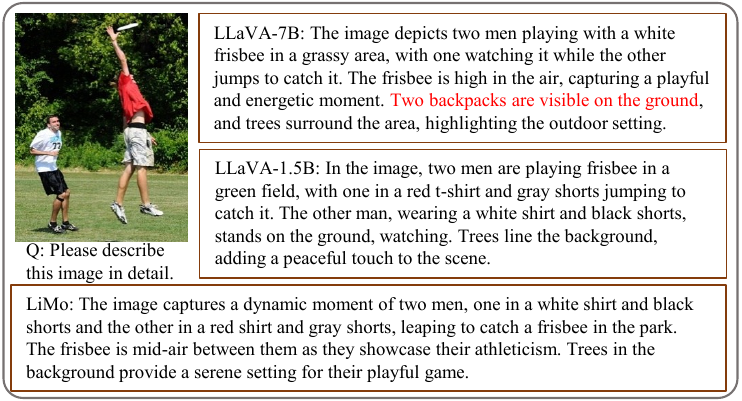}
\caption{Qualitative comparison across model scales and LiMo. Hallucinated content is highlighted in \textcolor[rgb]{1,0,0}{red}.}
\label{fig_6}
\end{figure}

Figure~\ref{fig_6} compares LLaVA-1.5B, LLaVA-7B, and LiMo on an Object HalBench example~\cite{CHAIR}. The large model gives a detailed description but introduces two unsupported backpacks. LiMo removes these objects while retaining the core scene details, improving faithfulness without simply shortening the response.
\section{Conclusion}

In this paper, we investigate the relationship between model scale and the hallucination problem. Surprisingly, our experiments reveal that scaling up improves object coverage more consistently than it reduces hallucination, and there remain substantial cases where smaller models respond correctly while larger ones hallucinate. Through token-level analysis, we further find that grounded predictions exhibit concentrated visual attention and low output uncertainty across model scales, whereas hallucinated predictions are characterized by diffuse attention and higher uncertainty. Motivated by these findings, we propose a simple yet effective training-free framework (\emph{i.e.,} LiMo) that enables cross-scale collaboration while retaining the large model as the primary generator. Its two modules, CAC and CLC, combine the attention signals and calibrate the output logits of the small and large models, respectively, to suppress visually unsupported predictions while preserving rich visual content. Extensive experiments across multiple benchmarks and model families demonstrate the effectiveness and efficiency of our method. We expect that our work can inspire our community to rethink how smaller models can be utilized to complement and enhance scaled-up models in mitigating hallucinations.

\section*{Acknowledgments}
This work was supported by the Fundamental Research Funds for the Central Universities.

\bibliography{aaai2027}

\end{document}